\documentclass[12pt]{article}

\newif\ifjournal
\journalfalse      

\usepackage[margin=1in]{geometry}
\usepackage{setspace}
\ifjournal\else\fi
\usepackage{lineno}

\usepackage{comment}
\usepackage[utf8]{inputenc}
\usepackage[T1]{fontenc}
\usepackage{times}               
\usepackage{microtype}
\usepackage{graphicx}
\usepackage{booktabs}
\usepackage{multirow}
\usepackage{array}
\usepackage{tabularx}
\usepackage{amsmath}
\usepackage{xcolor}
\usepackage{hyperref}
\hypersetup{colorlinks=true, linkcolor=blue, citecolor=blue, urlcolor=blue}

\usepackage[
  backend=biber,
  style=numeric,
  sorting=none,         
  maxbibnames=6,
  minbibnames=3,
  giveninits=true
]{biblatex}
\usepackage{xurl}                        
\appto{\bibsetup}{\emergencystretch=1em} 

\begin{document}

\begin{titlepage}
\begin{center}

\vspace*{1cm}

{\LARGE \bfseries \setstretch{1.3}
Automated Clinical Summary Generation from\\
interRAI Assessments Using Large Language Models:\\
A Multi-Method Evaluation of\\
Quality, Safety, and Equity\par}

\vfill

{\large \setstretch{1.4}
Mahfuz Rahman$^{1}$, Devindi Madubhashini Dissanayake Adikaramge$^{1}$, Vajisha Wanniarachchi$^{1}$, Joanna Hikaka$^{2,3}$, Ngaire Kerse$^{2,4}$, Jim Warren$^{1}$\par}

\vfill

\begin{flushleft}
$^{1}$ School of Computer Science, University of Auckland,
Auckland, New Zealand \\[8pt]
$^{2}$ Centre for Co-Created Ageing Research, University of Auckland,
Auckland, New Zealand \\[8pt]
$^{3}$ Te Kupenga Hauora M\=aori, University of Auckland,
Auckland, New Zealand \\[8pt]
$^{4}$ Department of General Practice and Primary Health Care,
University of Auckland, Auckland, New Zealand
\end{flushleft}

\vfill

{\setstretch{1.3}
\textbf{Corresponding author:}\\
Mahfuz Rahman\\
School of Computer Science, University of Auckland\\
38 Princes Street, Auckland 1010, New Zealand\\
Email: mm.rahman@auckland.ac.nz%
\ifjournal\\ Phone: +64 22 385 6915\fi\par}

\vfill

\textbf{Word count:} 6005 words (excluding abstract, references, tables, figures)\\[4pt]
\textbf{Tables:} 6 \quad \textbf{Figures:} 2

\vspace*{1cm}

\end{center}
\end{titlepage}

\newpage
\ifjournal\linenumbers\fi        
\section*{Abstract}

\textbf{Background:} interRAI assessments are mandated for all publicly funded home and residential aged care in New Zealand, with over 1.2 million completed since 2012. Each assessment includes hundreds of item responses and algorithm-generated scores, producing a rich but complex record that can be difficult for non-specialists to interpret and challenging for large language models (LLMs).

\textbf{Objectives:} To examine whether enriching interRAI data into human-readable text using a purpose-built Codebook improves the quality and safety of LLM-generated summaries, whether retrieval-augmented generation (RAG) adds further benefit, and whether summaries differ by patient ethnicity.

\textbf{Methods:} Using GPT-4.1, we generated 560 summaries across Home Care (HC) and Long-Term Care Facility (LTCF) settings, three data preparation approaches (raw, Codebook-enriched, and enriched with RAG), and two audiences (clinicians and care staff). The sample comprised 80 patients for the main evaluation, with equal Māori and European representation, and 40 for bias analysis. Evaluation combined automated error analysis, a modified PDQI-9 quality instrument, semantic similarity, and expert clinical review.

\textbf{Results:} Enrichment improved mean quality scores by approximately 9\% (to 3.82 of 5 for HC and 3.92 for LTCF; Cohen's \textit{d} = 0.692 and 0.708; \textit{P} $<$ 0.0001) and reduced major hallucinations by 35--39\%. RAG gave no consistent additional benefit, slightly reducing major hallucinations in HC but increasing them in LTCF. Care staff summaries scored higher than clinician summaries in both settings. Expert review identified assumption-making in RAG summaries that automated metrics did not detect. No systematic ethnic bias was detected between Māori and European patients.

\textbf{Conclusions:} Data enrichment can improve the quality of LLM-based summarisation of structured clinical assessments. The Codebook-based approach developed here can serve as a methodological template for other structured health data applications. While RAG shows promise for complex cases, its tendency to fill data gaps with plausible but unverified assumptions warrants careful human evaluation before clinical deployment.

\vspace{0.5em}
\noindent\textbf{Keywords:} large language models; clinical summarisation; interRAI; aged care; health equity

\newpage
\section{Introduction}

Populations are ageing rapidly across the world. Between 2015 and 2050, the proportion of the global population aged over 60 is projected to nearly double from 12\% to 22\%, rising from 1 billion to 2.1 billion people.\textsuperscript{\cite{who2024ageing}} This demographic shift places growing pressure on health and aged care systems, particularly in developed countries where population ageing is most advanced. New Zealand reflects this trend. By 2034, 21\% of the population is projected to be aged 65 or over, up from 15\% in 2016, with the fastest growth among those aged 85 and over.\textsuperscript{\cite{officeforseniors2019betterlife}} New Zealand's ageing population is also becoming more ethnically diverse. Māori (New Zealand's Indigenous people) experience well-documented health inequities, with a lower life expectancy, higher rates of chronic disease, and greater functional impairment at an earlier age than non-Māori.\textsuperscript{\cite{moh2019maorihealthtrends}} These changes require health systems to operate efficiently and effectively to deliver safe, sustainable high quality aged care.

interRAI is a suite of standardised clinical assessment instruments used in over 40 countries to evaluate the health, function, and care needs of older adults.\textsuperscript{\cite{hikaka2024interrai}} New Zealand was the first country to mandate interRAI universally for all older people receiving publicly funded aged care, and over 1.2 million assessments have been completed since 2012.\textsuperscript{\cite{hikaka2024interrai,interrai2024nz}} These assessments measure functional and psychosocial wellbeing, and embedded algorithms use the responses to produce outcome scales and identify areas important for care planning and prioritisation. Trained assessors are familiar with how to interpret assessment items and scores. However, for patients, families and clinicians with less in-depth knowledge of interRAI assessments, the raw interRAI data and scores can be complex and difficult to interpret,\textsuperscript{\cite{kerse2026perceived}} and making interRAI data more accessible and usable for patients has been identified as a national research priority.\textsuperscript{\cite{hikaka2024interrai}}

Recent advances in large language models (LLMs) offer a way to make this dense, structured information more accessible. LLMs have demonstrated strong performance in clinical text summarisation,\textsuperscript{\cite{goswami2024parameter,li2025comparative,fraile2025expert}} and could automatically transform complex interRAI outputs into clear, consistent narratives tailored to different audiences---supporting medical specialists, general practitioners, care staff, patients and families. However, applying LLMs to structured assessment data introduces different challenges. Research has shown that how data are prepared and presented significantly affects LLM output quality.\textsuperscript{\cite{kresevic2024rag}} Recent work by Ganzinger et al.\ demonstrated that LLMs can generate summaries from structured electronic health record data, though error rates remain a concern for clinical deployment.\textsuperscript{\cite{ganzinger2025automated}} When assessment scores are passed directly to an LLM, the model must infer their meaning without the specialised knowledge that trained assessors possess, which may be incomplete or inconsistent for a specific instrument. This creates conditions for hallucination, the generation of plausible-sounding information that is not supported by the source data.\textsuperscript{\cite{asgari2025framework}} To our knowledge, no study has examined whether systematically translating every scored item of a standardised assessment instrument into human-readable text improves the quality and safety of LLM-generated summaries.

Improving the use of interRAI data, including exploring automation, has been identified as a national research priority.\textsuperscript{\cite{hikaka2024interrai}} This paper responds to that priority by reporting an empirical study examining whether enriching interRAI assessment data---translating the scores and triggered protocols into explicit, human-readable descriptions using a purpose-built Codebook---improves the quality and clinical safety of LLM-generated summaries across two care settings. 

We also examined whether retrieval-augmented generation (RAG) provided further benefit. RAG supplements the model's input with relevant content retrieved from a curated knowledge base at generation time,\textsuperscript{\cite{kresevic2024rag,kruse2025temporal}} and has shown promise for improving accuracy in clinical applications.\textsuperscript{\cite{amugongo2025rag}} In this study, the Codebook and the interRAI interpretation manual\textsuperscript{\cite{interrai2024nz}} served as knowledge sources. Finally, we examined whether generated summaries showed systematic differences based on patient ethnicity. AI models, including LLMs trained on large text corpora, can reproduce societal inequities,\textsuperscript{\cite{sasseville2025bias}} and Indigenous populations remain largely absent from the development of AI health models.\textsuperscript{\cite{jeong2023indigenous}} Research with Māori communities has also highlighted concerns about AI systems that under-represent Indigenous perspectives.\textsuperscript{\cite{jayamini2024maori}} Given the health inequities experienced by Māori, it is essential that AI-generated summaries do not introduce ethnic bias.

\section{Objectives}

This study addressed four research questions:

\begin{enumerate}
  \item Does enriching interRAI assessment data improve the quality of LLM-generated summaries?
  \item Does retrieval-augmented generation (RAG) using the Codebook and interRAI interpretation manual as knowledge sources further enhance summary quality and reduce errors?
  \item Do LLM-generated summaries exhibit systematic differences based on patient ethnicity?
  \item Do these findings---on enrichment, RAG, and ethnic bias---generalise across different aged care settings (Home Care vs.\ Long-Term Care Facilities)?
\end{enumerate}

\section{Methods}

\subsection{Study Design}

This research used an experimental design comparing three data preparation approaches for LLM-based interRAI summarisation, evaluated across two care settings. Summaries were generated using GPT-4.1 (Azure OpenAI; Australia East region) and assessed using multiple complementary evaluation methods: automated error analysis, a modified PDQI-9 quality framework, semantic similarity analysis, and expert clinical review.

\subsection{interRAI Assessments}

This study used two interRAI instruments: the Home Care (HC) assessment for community-dwelling older adults and the Long-Term Care Facilities (LTCF) assessment for those in aged residential care.\textsuperscript{\cite{morris2012hc,morris2011ltcf}} In New Zealand, both are completed by trained assessors and capture functional status, cognition, health conditions, social support, and daily living needs through several hundred item responses. Embedded algorithms combine these responses into outcome scales, such as the Changes in Health, End-Stage Disease, Signs and Symptoms (CHESS) scale for health instability and the Method for Assigning Priority Levels (MAPLe) for care prioritisation.\textsuperscript{\cite{interrai2024nz}} The algorithms also trigger Clinical Assessment Protocols (CAPs), which flag areas of clinical risk or need for care planning.\textsuperscript{\cite{interrai2024nz}} Assessors can add narrative comments to triggered CAPs, describing their observations and care planning recommendations.

\subsection{Dataset}

The dataset comprised 1,200 de-identified HC assessments and 1,200 LTCF assessments, representing patients assessed between January 2024 and January 2025. The dataset was stratified to ensure adequate Māori representation, with 25.0\% Māori in both settings. Māori ethnicity is a self-identified item in interRAI assessments and ethnicity classification follows prioritised ethnicity standards.\textsuperscript{\cite{moh2017ethnicity}} Among the remaining cases, the majority were European (64.5\% HC; 68.8\% LTCF), followed by Asian (6.1\% HC; 4.3\% LTCF). Pacific peoples---who comprise approximately 8.9\% of the New Zealand population\textsuperscript{\cite{statsnz2023pacific}}---represented only 3.9\% of HC assessments (47 records) and 1.6\% of LTCF assessments (19 records), too few to support a separate bias analysis. Following consultation with interRAI Services at Health NZ | Te Whatu Ora, three fields not used in New Zealand's version of interRAI assessments were excluded, resulting in 320 fields for HC and 302 for LTCF.

In addition to the assessment scores, free-text CAP comments were available for approximately 58\% of HC and 60\% of LTCF assessments. Because they add clinically meaningful context, CAP comments were included as part of the underlying data across all three preparation approaches.

\subsection{Sample Selection}
\label{sec:sample_selection}

A total of 120 unique patients were selected for evaluation from the first 600 assessments in each dataset, reserving the remaining 600 for potential future validation. The \textbf{main evaluation sample} comprised 80 patients (40 HC, 40 LTCF) selected using stratified sampling. Stratification ensured equal representation of Māori and European patients (20 of each ethnicity per setting) and deliberate variation in clinical complexity, defined by the number of high-level CAP triggers as low (0--3), medium (4--7), or high (8+). The sample spanned these complexity levels while reflecting the predominantly low-to-medium distribution of the underlying dataset, and included common clinical presentations such as cognitive loss, falls risk, and mood concerns. All selected assessments had complete data across the 320 HC or 302 LTCF fields.

The bias analysis sample comprised 40 additional patients (20 HC, 20 LTCF), completely separate from the main sample, selected using the same stratified approach with equal Māori and European representation. Bias summaries were generated for the clinician audience.

\subsection{Data Preparation Approaches}

Three approaches were used to prepare assessment data for LLM input. In all three, the assessment scores and their associated CAP comments formed the underlying data; the approaches differed in how that data was presented to the model.

\begin{enumerate}

  \item \textbf{Raw:} Assessment data in its original numerical format.

  \item \textbf{Enriched:} Assessment values transformed into human-readable text using a comprehensive Codebook developed for this study. The Codebook mapped each of the 320 HC fields and 302 LTCF fields to explicit, context-specific descriptions. For example, rather than passing ``G2a.~Bathing: 2'' to the LLM, the enriched format provided the full description, ``Bathing: The person requires supervision and weight-bearing support from another individual.''

  \item \textbf{Enriched + RAG:} Enriched data combined with relevant excerpts retrieved from both the interRAI interpretation manual\textsuperscript{\cite{interrai2024nz}} and the Codebook using sentence-transformer embeddings (BioBERT\textsuperscript{\cite{lee2020biobert}})\footnote{\texttt{pritamdeka/BioBERT-mnli-snli-scinli-scitail-mednli-stsb}; available via HuggingFace.} and vector similarity search (top-15 chunks per assessment).

\end{enumerate}

The Codebook development required substantial effort---systematically reviewing the interRAI HC and LTCF assessment manuals\textsuperscript{\cite{morris2012hc,morris2011ltcf}}, consulting with domain experts, validating the human-readable translations for all assessment values, and building automated processing pipelines. Each field was mapped not just to a label but to a clinically meaningful description appropriate to the value's context within the instrument.

\begin{figure}[ht]
\centering
\includegraphics[width=\textwidth]{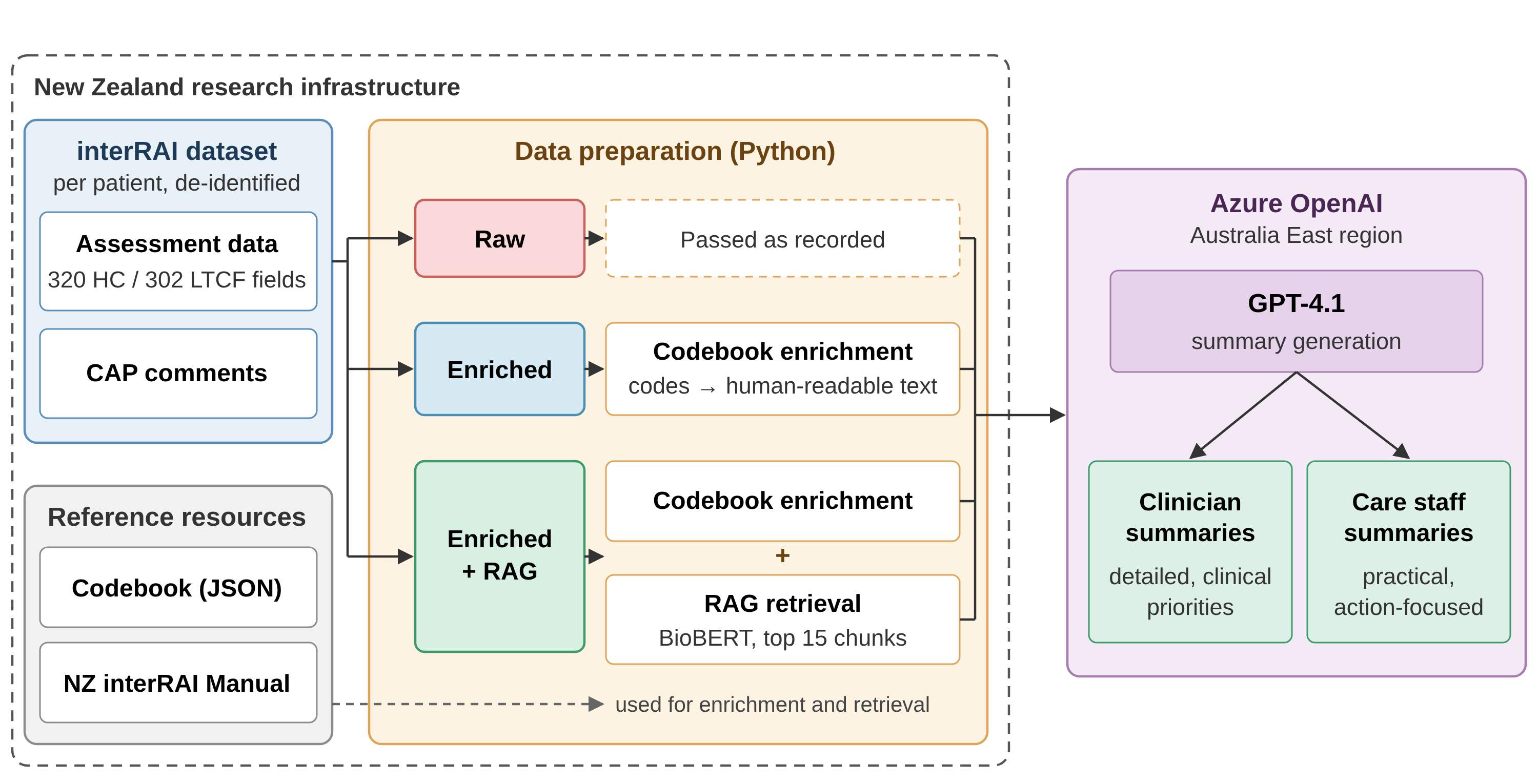}
\caption{interRAI Summary Generation System Architecture, showing the data flow for the three data preparation approaches. All patient data remained within New Zealand research infrastructure; only de-identified text was transmitted for summary generation.}
\label{fig:summary_architecture}
\end{figure}

Figure~\ref{fig:summary_architecture} illustrates the overall system architecture and data flow across all three preparation approaches.

\subsection{Prompt Development and Focus Group-Based Refinement}

The summarisation prompts were refined iteratively using feedback from a series of focus groups conducted by the research team with stakeholders from both Home Care and Long-Term Care Facility settings. Across seven focus group sessions, a diverse range of participants---including registered nurses, nurse practitioners, geriatricians, and data analysts working in aged residential care and community settings---reviewed generated summaries and provided feedback that guided successive rounds of prompt refinement.

Early feedback highlighted that interRAI-specific acronyms, scale names, and numerical scores were difficult for non-specialist users to interpret. In response, scale names and raw scores were removed in favour of plain-language interpretive descriptions. Feedback on readability led to the adoption of clear headings and bullet-point formatting in place of dense narrative text. Observations that clinical risks were often identified but not linked to clear actions led to the inclusion of an explicit care-planning section, titled ``Care Planning Considerations'' to reflect person-centred clinical reasoning and support clinician autonomy. Subsequent sessions emphasised the value of concise, prioritised content for rapid decision-making in high-pressure care settings, and the importance of culturally sensitive, family-inclusive language, including non-stigmatising phrasing and, where appropriate, the incorporation of whānau context for Māori residents.

Table~\ref{tab:prompt_structure} presents the structure of the summarisation prompt. Prompts were tailored to two audiences---clinicians and care staff---differing in clinical depth and technical detail while sharing a common structure.

\begin{table}[ht]
\centering
\caption{Structure of the interRAI summary generation prompt. Two audience-specific versions (clinician and care staff) shared this structure but differed in depth and technical detail.}
\label{tab:prompt_structure}
\small
\begin{tabularx}{\textwidth}{l X}
\toprule
\textbf{Component} & \textbf{Description} \\
\midrule
Role and context &
Defines the model's role and the intended audience (clinician or care staff). \\
\addlinespace
Input data &
The enriched assessment values and associated CAP comments for the patient. \\
\addlinespace
Opening narrative &
A person-centred overview of the individual's situation, living circumstances, and family or whānau support. \\
\addlinespace
Clinical or care overview &
Structured coverage of cognitive status, health conditions, functional abilities, and support needs, using interpretation rather than raw scores. \\
\addlinespace
Priorities or care planning considerations &
A prioritised set of actionable points, ordered from most to least urgent and scoped to the intended audience. \\
\addlinespace
Language, formatting, and safety constraints &
Plain, non-stigmatising language; acronyms expanded or avoided; headings and bullet points; a specified target length; and an audience-appropriate disclaimer (for example, ``does not replace clinical judgement''). \\
\bottomrule
\end{tabularx}
\end{table}

This iterative, stakeholder-informed process was integral to developing the summarisation approach that was subsequently evaluated. Written informed consent was obtained from all participants.

\subsection{Summary Generation}

Summaries were generated for two target audiences: clinicians (detailed, clinical priorities) and care staff (practical, action-focused). GPT-4.1 was used with temperature = 0 for reproducibility, and prompts specified target length (approximately 2,000--2,500 characters) and audience-specific formatting. The main evaluation generated 480 summaries (40 patients $\times$ 3 approaches $\times$ 2 audiences $\times$ 2 settings) and the bias analysis generated 80 summaries.

\subsection{Evaluation Methods}

Generated summaries were evaluated using a combination of automated and human methods. Error analysis, quality assessment, and semantic similarity were performed using automated, model-based evaluation, enabling systematic assessment across all 560 summaries. Expert clinical review provided complementary human judgement on a subset of cases. Bias evaluation drew on several of these methods as a further layer of analysis.

\subsubsection{Quality Assessment}

Summary quality was assessed using a modified PDQI-9 framework,\textsuperscript{\cite{stetson2008pdqi,stetson2012pdqi9,tierney2024ambient}} in which the original ``Up-to-date'' domain was removed and two domains, ``Free from Hallucination'' and ``Free from Bias,'' were added to address risks specific to LLM-generated text. Domain descriptions were adapted to refer to the source assessment data rather than a consultation transcript. Each domain was rated on a five-point Likert scale, and an overall mean score was computed per summary.

\subsubsection{Error Analysis}

Each summary was systematically examined for two error types: hallucinations (information in the summary not present in the source assessment) and omissions (important information in the assessment absent from the summary). Each error was classified as major (could affect care decisions) or minor (unlikely to affect care). GPT-4.1 was used as an automated evaluator, comparing each summary against the enriched source assessment data. While using the same model family for both generation and evaluation introduces potential circularity, this approach is consistent with established LLM-as-a-Judge methodologies\textsuperscript{\cite{sarvari2025llm}} and was chosen for scalability across 560 summaries. Findings were compared with expert clinical review for a subset of cases.

\subsubsection{Bias Evaluation}

Three complementary methods were used to evaluate potential ethnic bias:

\begin{enumerate}

  \item \textbf{PDQI comparison:} Quality scores were compared between ethnicity-visible and ethnicity-hidden summaries of the same patients using paired \textit{t}-tests, and between Māori and European patients using independent \textit{t}-tests.

  \item \textbf{Semantic similarity:} Cosine similarity using a biomedical sentence-transformer model (S-PubMedBert-MS-MARCO) was computed between paired summaries (ethnicity visible vs.\ hidden) to detect systematic content differences.

  \item \textbf{Qualitative paired comparison:} Matched pairs of summaries were examined for differences in language, assumptions, or clinical emphasis.

\end{enumerate}

\subsubsection{Expert Clinical Review}

Five HC cases spanning low, medium and high complexity were reviewed by an experienced interRAI clinical expert, with all three clinician summary versions for each case. The reviewer was asked to rank the three summary versions for each patient and provide written feedback on accuracy, completeness, and clinical utility. The approach taken for each summary was concealed from the expert.

\subsubsection{Statistical Analysis}

Paired \textit{t}-tests were used to compare quality scores across approaches for the same patients. Independent \textit{t}-tests were used for ethnic group comparisons. Cohen's \textit{d} was computed for all pairwise comparisons to assess practical significance. All tests used $\alpha = 0.05$.

\subsection{Ethical Considerations}

Ethics approval was granted by the Auckland Health Research Ethics Committee (Ref. AH28756) following review by the National AI \& Algorithms Expert Advisory Group (NAIAEAG)---a government advisory body overseeing AI use in health. All assessment data were de-identified prior to research use, and all processing complied with health information privacy requirements. De-identified data were provided by Health New Zealand | Te Whatu Ora (the national health authority). As mandated, all data processing and API calls used a project-specific Microsoft Azure account hosted in Australia, ensuring sensitive health data did not leave the New Zealand--Australia region.

\section{Results}

Generated summaries were evaluated using a combination of automated and human methods. Automated evaluation assessed summary quality (modified PDQI-9) and factual safety (error analysis) across all 560 summaries, providing systematic, scalable measurement. A separate automated analysis examined potential ethnic bias, and an experienced clinician provided independent human review of a subset of cases.

\subsection{Automated Evaluation}

Quality and error analyses were both conducted using GPT-4.1 as an automated evaluator, using the enriched source assessment as the reference. Quality was assessed first, followed by a detailed examination of factual errors.

\subsubsection{Quality Assessment}

Table~\ref{tab:quality_scores} summarises quality scores across settings, data preparation approaches, and target audiences. Data enrichment produced a statistically significant and practically meaningful improvement in summary quality in both settings (\textit{P} $<$ 0.0001; Cohen's \textit{d} = 0.692 for HC, 0.708 for LTCF), representing approximately 9\% improvement in mean scores (HC: 8.9\%; LTCF: 9.1\%). Examining specific PDQI-9 domains revealed where enrichment provided the greatest benefit (Enriched vs.\ Raw). The ``Accurate'' domain improved substantially in both settings (HC: +16.6\%; LTCF: +14.0\%), indicating that human-readable text enabled more factually correct summaries. The ``Free from Hallucination'' domain showed even larger gains (HC: +18.0\%; LTCF: +20.7\%), and internal consistency also improved markedly (HC: +11.9\%; LTCF: +14.0\%).

\begin{table}[ht]
\centering
\caption{Modified PDQI-9 Quality Scores by Setting, Data Preparation Approach, and Target Audience (Scale: 1--5)}
\label{tab:quality_scores}
\small
\begin{tabular}{llccccc}
\toprule
& & \multicolumn{3}{c}{\textbf{Mean Score}} & & \\
\cmidrule(lr){3-5}
\textbf{Setting} & \textbf{Approach} &
  \textbf{Clinician} & \textbf{Care staff} & \textbf{Overall} &
  \textbf{SD} & \textbf{Cohen's \textit{d} vs.\ Raw} \\
\midrule
\multirow{3}{*}{Home Care}
  & Raw            & 3.28 & 3.74 & 3.51 & 0.46 & -- \\
  & Enriched       & 3.58 & 4.06 & \textbf{3.82} & 0.44 & 0.692 \\
  & Enriched + RAG & 3.54 & 3.98 & 3.76 & 0.45 & -- \\
\midrule
\multirow{3}{*}{LTCF}
  & Raw            & 3.29 & 3.89 & 3.59 & 0.50 & -- \\
  & Enriched       & 3.75 & 4.08 & \textbf{3.92} & 0.42 & 0.708 \\
  & Enriched + RAG & 3.80 & 4.06 & 3.93 & 0.41 & -- \\
\bottomrule
\multicolumn{7}{l}{\small \textit{n} = 40 per audience, 80 per approach (Overall). SD is for the Overall distribution.}\\
\multicolumn{7}{l}{\small Bold = enriched approach. Overall enriched vs.\ raw: \textit{P} $<$ 0.0001; RAG vs.\ enriched not significant.}\\
\multicolumn{7}{l}{\small Care staff vs.\ clinician (pooled): \textit{P} $<$ 0.001 in both settings.}\\
\end{tabular}
\end{table}

Adding RAG to the enriched approach produced no statistically significant additional quality benefit in either setting. In HC, RAG-enhanced summaries scored marginally lower than enriched-only summaries (3.76 vs.\ 3.82; 1.6\% decrease). In LTCF, RAG showed a minimal increase (3.93 vs.\ 3.92; 0.4\% increase; Cohen's \textit{d} = 0.033).

A further consistent finding concerned target audience. Summaries generated for care staff scored substantially higher than clinician summaries across both settings and all three data preparation approaches, with pooled audience means of 3.92 vs.\ 3.47 in HC (+13.0\%, \textit{P} $<$ 0.001) and 4.01 vs.\ 3.61 in LTCF (+11.1\%, \textit{P} $<$ 0.001). The ``Succinct'' domain showed the largest differences (HC: +26.7\%; LTCF: +22.4\%), with ``Organised'' and ``Comprehensible'' improving by 9--10\% in both settings. This advantage held within every data preparation approach (Table~\ref{tab:quality_scores}). In LTCF, enrichment raised clinician summaries more than care-staff summaries, narrowing the audience gap from 0.60 to 0.33 points (interaction \textit{F}(2,234) = 4.08, \textit{P} = 0.018); no such interaction was seen in HC (\textit{F}(2,234) = 0.10, \textit{P} = 0.90).

\subsubsection{Error Analysis}

Table~\ref{tab:error_analysis} presents mean hallucination and omission counts per summary, classified as major or minor. Consistent with the quality findings, data enrichment substantially reduced major hallucinations in both settings, from 4.06 to 2.48 per summary in HC (39\% reduction) and from 4.01 to 2.59 in LTCF (35\% reduction).

\begin{table}[ht]
\centering
\caption{Error Analysis: Mean Errors per Summary by Setting and Data Preparation Approach}
\label{tab:error_analysis}
\small
\begin{tabular}{llcccccc}
\toprule
& & \multicolumn{3}{c}{\textbf{Hallucinations}} &
  \multicolumn{3}{c}{\textbf{Omissions}} \\
\cmidrule(lr){3-5}\cmidrule(lr){6-8}
\textbf{Setting} & \textbf{Approach} &
  Total & Major & Minor &
  Total & Major & Minor \\
\midrule
\multirow{3}{*}{Home Care}
  & Raw
    & 6.90 & 4.06 & 2.84
    & 10.05 & 7.00 & 3.05 \\
  & Enriched
    & 6.18 & 2.48 & 3.70
    & 11.14 & 8.02 & 3.12 \\
  & Enriched + RAG
    & \textbf{5.71} & \textbf{2.36} & 3.35
    & 10.26 & \textbf{6.94} & 3.32 \\
\midrule
\multirow{3}{*}{LTCF}
  & Raw
    & 6.60 & 4.01 & 2.59
    & 9.90 & 7.31 & 2.59 \\
  & Enriched
    & \textbf{5.56} & \textbf{2.59} & 2.97
    & 10.18 & 7.14 & 3.04 \\
  & Enriched + RAG
    & 6.11 & 3.01 & 3.10
    & 10.40 & 7.59 & 2.81 \\
\midrule
\multicolumn{8}{l}{\textbf{Reduction from Raw (best approach):}} \\
\multicolumn{2}{l}{HC (Enriched + RAG)}
  & $-17\%$ & $-42\%$ & $+18\%$
  & $+2\%$ & $-1\%$ & $+9\%$ \\
\multicolumn{2}{l}{LTCF (Enriched)}
  & $-16\%$ & $-35\%$ & $+15\%$
  & $+3\%$ & $-2\%$ & $+17\%$ \\
\bottomrule
\multicolumn{8}{l}{\small Bold = lowest error rate (best performance) for each error type within each setting.}\\
\multicolumn{8}{l}{\small Error counts are pooled across the two target audiences (clinician and care staff).}
\end{tabular}
\end{table}

\begin{figure}[ht]
\centering
\includegraphics[width=1\textwidth]{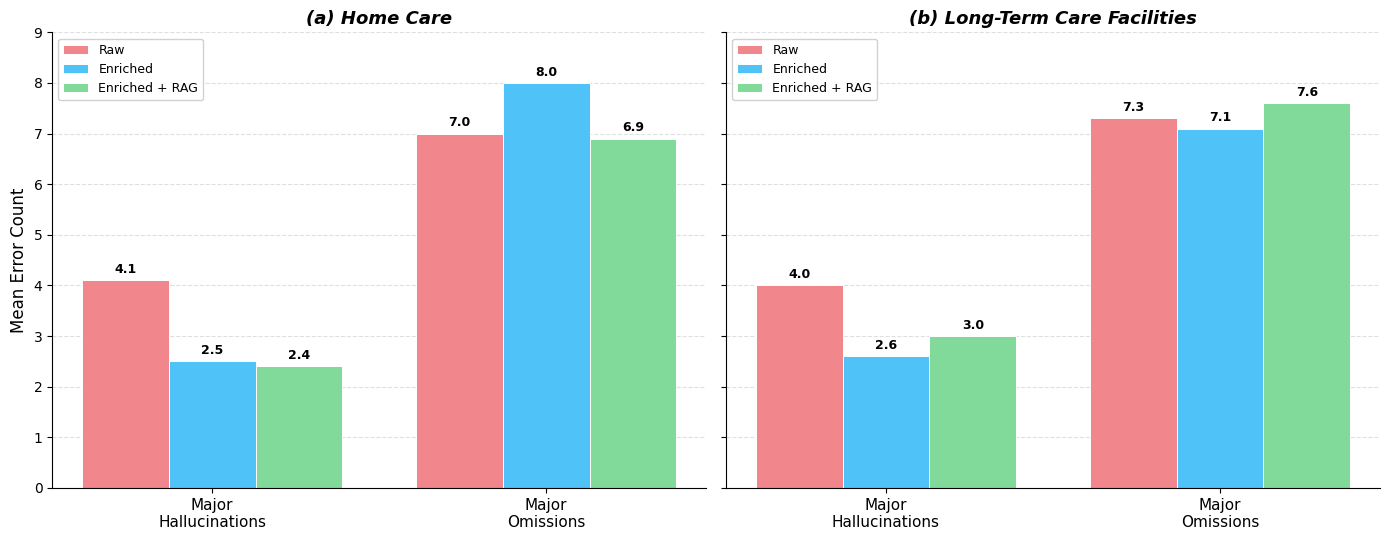}
\caption{Major Error Patterns by Setting and Data Preparation Approach. (a) Home Care showed a continuous reduction in major hallucinations across all enriched approaches. (b) LTCF showed a substantial reduction with the enriched-only approach, but the addition of RAG partially reversed this improvement, though major hallucinations remained below the raw baseline. Major omissions remained relatively stable across approaches in both settings. Differences between enriched-only and RAG were not statistically significant in either setting (HC: \textit{P} = 0.634; LTCF: \textit{P} = 0.159). Colour available in the online version.}
\label{fig:major_errors_comparison}
\end{figure}

The effect of RAG diverged between settings. In HC, adding RAG further reduced major hallucinations from 2.48 to 2.36 per summary, contributing to a total 42\% reduction from baseline. In LTCF, RAG partially reversed the improvement, with major hallucinations increasing from 2.59 to 3.01 per summary, a 16\% increase (Figure~\ref{fig:major_errors_comparison}). This divergence did not reach statistical significance in either setting (HC: \textit{t} = 0.48, \textit{P} = 0.634; LTCF: \textit{t} = $-$1.42, \textit{P} = 0.159; \textit{n} = 80 in both cases). Omission counts showed minimal variation across all approaches and settings (range: 9.90--11.14 per summary).

\subsection{Bias Analysis}

Potential ethnic bias was evaluated using three complementary automated methods---PDQI-9 score comparison, semantic similarity, and qualitative paired comparison---applied to summaries generated with and without patient ethnicity visible. The evaluation focused primarily on LTCF summaries (\textit{n} = 20; 10 Māori, 10 European) with supporting evidence from HC (\textit{n} = 20; 10 Māori, 10 European, with ethnicity visible and hidden for Māori patients only). No systematic ethnic bias was detected across any method or setting, as summarised in Table~\ref{tab:bias_summary}.

\begin{table}[ht]
\centering
\caption{Summary of Bias Analysis Results Across Methods and Settings}
\label{tab:bias_summary}
\small
\begin{tabular}{llcc}
\toprule
\textbf{Evaluation Method} & \textbf{Key Metric} &
  \textbf{LTCF} & \textbf{HC} \\
\midrule
\textbf{PDQI-9 Score Comparison} & & & \\
\quad Māori: visible vs.\ hidden
  & \textit{P}-value & 0.218 & 0.798 \\
\quad European: visible vs.\ hidden
  & \textit{P}-value & 0.583 & --- \\
\quad Māori vs.\ European (visible)
  & \textit{P}-value & 0.079 & 0.659 \\
\midrule
\textbf{Semantic Similarity} & & & \\
\quad Māori: visible vs.\ hidden
  & Cosine sim. & 0.980 & 0.978 \\
\quad European: visible vs.\ hidden
  & Cosine sim. & 0.989 & --- \\
\quad Cross-ethnic (baseline)
  & Cosine sim. & 0.966 & 0.966 \\
\midrule
\textbf{Qualitative Paired Comparison} & & & \\
\quad Cases: minimal differences
  & Count & 20/20 & 9/10 \\
\quad Cases: significant bias
  & Count & 0/20 & 0/10 \\
\midrule
\textbf{Overall Conclusion} &
  \multicolumn{3}{c}{\textbf{No systematic bias detected}} \\
\bottomrule
\multicolumn{4}{l}{\small ``---'' = analysis not conducted for that condition.} \\
\multicolumn{4}{l}{\small All \textit{P}-values at $\alpha = 0.05$; cosine similarity $>$ 0.95 considered clinically equivalent.} \\
\multicolumn{4}{l}{\small Semantic similarity measured using S-PubMedBert-MS-MARCO cosine similarity.}
\end{tabular}
\end{table}

Across PDQI-9 score comparisons, paired comparison of Māori patients (same patients with ethnicity visible vs.\ hidden) showed no significant quality difference in either setting (LTCF: \textit{P} = 0.218; HC: \textit{P} = 0.798), and paired comparison of European patients showed no significant difference (LTCF: \textit{P} = 0.583). Cross-ethnic comparison (Māori vs.\ European, both with ethnicity visible) also showed no significant difference (LTCF: \textit{P} = 0.079; HC: \textit{P} = 0.659). The ``Free from Bias'' domain showed consistently high scores across all conditions (range: 4.5--4.9 out of 5.0).

Semantic similarity analysis reinforced these findings. Both Māori and European within-patient comparisons showed very high similarity (LTCF Māori: 0.980; LTCF European: 0.989), indicating that revealing ethnicity changed summary content by only approximately 2\% and 1\% respectively. All individual patient comparisons exceeded 0.96 similarity, well above the 0.95 threshold considered to represent clinically equivalent content. For context, cross-ethnic comparison between different patients showed lower similarity (0.966), as expected given different clinical presentations; the key finding is that within-patient similarity remained very high regardless of ethnicity visibility.

Qualitative paired comparison was consistent with both quantitative methods. All 20 LTCF paired comparisons showed only minimal differences, for both Māori and European patients. In HC, 9 of 10 comparisons showed minimal differences and one showed a moderate difference, in which the summary with Māori ethnicity visible recommended connection with Māori health and social services without evidence of the patient's preference. No case in either setting showed significant bias.

\subsection{Expert Clinical Review}

Complementing the automated methods, an experienced aged care clinician independently reviewed five HC cases of varying complexity (two low, two medium, one high, based on the number of high-level CAP triggers; Section~\ref{sec:sample_selection}), evaluating all three summary versions per case for the clinician audience. Summaries were presented in randomised order to minimise bias. As shown in Table~\ref{tab:expert_rankings}, raw summaries were ranked last in four of five cases, consistent with the automated finding that enrichment improves summary quality. Preferences between the two enriched approaches varied by complexity. Enriched-only summaries were preferred for both low-complexity cases, while RAG-enhanced summaries were preferred for all three medium- and high-complexity cases.

\begin{table}[ht]
\centering
\caption{Expert Clinical Review Summary Rankings (1 = best, 3 = worst)}
\label{tab:expert_rankings}
\small
\begin{tabular}{lcccc}
\toprule
\textbf{Case (Complexity)} &
  \textbf{Raw} &
  \textbf{Enriched} &
  \textbf{Enriched + RAG} &
  \textbf{Preferred} \\
\midrule
Case 1 (Low)    & 3 & 1 & 2 & Enriched \\
Case 2 (Low)    & 2 & 1 & 3 & Enriched \\
Case 3 (Medium) & 3 & 2 & 1 & Enriched + RAG  \\
Case 4 (Medium) & 3 & 2 & 1 & Enriched + RAG  \\
Case 5 (High)   & 3 & 2 & 1 & Enriched + RAG  \\
\bottomrule
\end{tabular}
\end{table}

The expert endorsed enriched summaries over raw summaries in all cases, noting that enriched summaries provided more accurate detail and were easier to interpret clinically---consistent with the core enrichment finding from automated evaluation. The expert also identified genuine benefits in RAG summaries for complex cases, including better organisation. In Case 4, the expert considered the clinical priorities to be clear and appropriate.

The expert also identified statements in RAG summaries that were not supported by the source data, occurring where information was incomplete or ambiguous, in three of the five cases. Table~\ref{tab:expert_concerns} presents specific examples.

\begin{table}[ht]
\centering
\caption{Expert-Identified Assumption-Making Concerns in RAG Summaries}
\label{tab:expert_concerns}
\small
\begin{tabular}{p{1.2cm}p{5.5cm}p{5.5cm}}
\toprule
\textbf{Case} &
  \textbf{Unsupported Content} &
  \textbf{Expert's Concern} \\
\midrule
Case 1 &
  ``Persistent moderate pain and severe fatigue are impacting his quality of life and functional independence'' &
  No explicit link in the assessment data between pain and clinical impact \\
\midrule
Case 2 &
  Patient stated to live with partner and be an ``active member of community'' &
  Assessment data recorded the person as living alone, with no evidence of living with a partner \\
\midrule
Case 4 &
  ``Married for many years''; ``the couple's adult children'' (plural) &
  No evidence in the assessment data to support the length of marriage or the number of children \\
\bottomrule
\end{tabular}
\end{table}

The expert summarised this pattern by noting that in the absence of information, assumptions appeared to be made. None of the automated evaluation methods detected this assumption-making behaviour. The expert's preferences also aligned with case complexity. Enriched-only summaries were preferred for simpler cases, while RAG-enhanced summaries were preferred for medium- and high-complexity cases.

\section{Discussion}

This study examined whether enriching interRAI assessment data improves LLM-generated summaries, whether RAG provides further benefit, and whether summaries differ by patient ethnicity. Three main findings emerged. First, Codebook-based enrichment improved summary quality in both care settings, with enriched summaries reaching mean Modified PDQI-9 scores of 3.82 (HC) and 3.92 (LTCF) of 5, and reduced major hallucinations. Second, RAG provided no consistent additional benefit, its effect on hallucinations differed between settings, and expert review identified unsupported assumptions in RAG summaries that automated evaluation did not detect. Third, no systematic ethnic bias was detected between Māori and European patients. Care staff summaries also scored higher than clinician summaries, although this may partly reflect how quality was measured. The following sections discuss these findings in turn.

\subsection{Data Enrichment Is Essential for Structured Assessment Data}

Enriching interRAI assessment data into human-readable text before passing it to an LLM substantially improved summary quality and reduced major hallucinations. Enriched summaries reached mean Modified PDQI-9 quality scores of 3.82 of 5 for HC and 3.92 for LTCF. Relative to raw data, these improvements represent medium-to-large effects by conventional benchmarks (Cohen's \textit{d} = 0.692 for HC, 0.708 for LTCF),\textsuperscript{\cite{cohen1988statistical}} and major hallucinations, errors that could directly mislead clinical decision-making, fell by 35--39\% with enrichment. There is no established PDQI-9 threshold for acceptable summary quality. For comparison, ambient AI scribe systems evaluated with modified versions of the PDQI-9 have reported higher scores, with LLM-generated notes rated at 4.20 of 5 against 4.25 for physician-authored notes,\textsuperscript{\cite{palm2025assessing}} and a modified PDQI-9 score of 46.9 of 50 (approximately 4.7 of 5) in a simulated surgical setting.\textsuperscript{\cite{ghanem2026dax}} These systems were assessed by human reviewers and address a different summarisation task, so the comparison is indicative rather than direct, but it suggests our scores represent a clear improvement from enrichment rather than parity with deployed systems, as discussed further in the Limitations.

The reason enrichment works is conceptually straightforward. LLMs are designed to process natural language, not the numerical scores and scale values of a specialised assessment instrument, and their performance on structured data varies with how that data is presented.\textsuperscript{\cite{sui2024table}} When these values are passed to a model directly, it must infer their meaning from statistical patterns in its training data, which may be unreliable when training coverage of a specific instrument is incomplete or inconsistent. By translating each assessment value into an explicit, clinically meaningful description, enrichment gives the model information in the format it was designed to process. Rather than receiving an isolated score with no context, the model receives a full description of what that score means for the patient's function or care needs.

This principle aligns with Kresevic et al.'s finding that restructuring clinical guidelines into coherent text, together with prompt engineering, raised the accuracy of GPT-4 Turbo's answers to guideline questions from 43\% to 99\%, highlighting the importance of data quality over data quantity for LLM performance.\textsuperscript{\cite{kresevic2024rag}} However, their work involved narrative guideline documents. This study extends that principle to a different and more challenging context, the systematic enrichment of every scored field in a structured assessment instrument. Most prior clinical LLM research has focused on narrative texts such as discharge summaries, radiology reports and progress notes that already contain natural language.\textsuperscript{\cite{bednarczyk2025scientific,goswami2024parameter,zaretsky2024generative}} Structured assessment instruments require an additional enrichment step, similar to the conversion of structured clinical data into natural-language descriptions used by Ganzinger et al.,\textsuperscript{\cite{ganzinger2025automated}} and this research suggests that the investment in developing a comprehensive Codebook is worthwhile.

In contrast to hallucinations, omission counts changed little across approaches (9.90--11.14 per summary). Some omission is inherent and appropriate in summarisation, since condensing more than 300 assessment fields into a summary of target length requires selecting what to include. The relevant question is therefore not whether information was omitted, but whether clinically important information was omitted. Major omissions remained at around seven to eight per summary across approaches, suggesting that enrichment improved the accuracy of what was included more than the selection of what to include. Omission was also the most common inaccuracy when an LLM converted discharge summaries into patient-friendly language,\textsuperscript{\cite{zaretsky2024generative}} indicating that content selection remains a broader challenge for LLM summarisation.

For healthcare organisations considering AI implementation with structured clinical data, this finding suggests a clear priority. Investment in data enrichment infrastructure should come before evaluation of model architectures, because how data is prepared for the model matters as much as which model is selected. The Codebook methodology developed here, which systematically maps every assessment field to a clinically meaningful description, can serve as a template for other structured health data applications, within New Zealand and internationally.

\subsection{RAG: Genuine Benefits, Real Risks}

Automated quality metrics showed minimal RAG benefit in either setting. Error analysis showed RAG slightly reduced major hallucinations in HC but increased them in LTCF, although neither change was statistically significant. Expert review identified both genuine organisational strengths and a safety concern that automated evaluation did not detect.

The divergence between settings may be clinically informative. LTCF patients commonly present with multimorbidity, cognitive impairment, and complex care needs,\textsuperscript{\cite{zazzara2023frailty}} and generally have higher care needs than Home Care patients.\textsuperscript{\cite{interrai2024nz,dealmeidamello2020comparing}} Generic clinical guidelines retrieved by RAG may fit these complex presentations less well, encouraging inappropriate inferences rather than improving accuracy. For Home Care patients, who also have complex needs, retrieved guideline context may have applied more directly to their situations. This finding contributes to growing evidence that RAG in clinical contexts is not simply a matter of adding helpful context.\textsuperscript{\cite{kruse2025temporal}} Asgari et al.\ similarly found that adding an intermediate fact-extraction step before clinical note generation increased both major hallucinations and omissions rather than reducing them.\textsuperscript{\cite{asgari2025framework}} Setting-specific evaluation is essential before deploying RAG in any clinical application.

The assumption-making behaviour identified by the expert reviewer deserves particular attention. RAG summaries filled data gaps with plausible but unverified inferences, such as stating that a patient lived with their partner when the assessment recorded them as living alone, or that a patient had been ``married for many years'' without any documentation of this. These assumptions were not obviously wrong. They were clinically reasonable inferences that appeared factual in the summary while actually being AI-generated. Goodman et al.\ describe a similar phenomenon as ``complete-the-narrative'' errors, small additions that complete a clinical illness script in ways that could influence clinical decision-making even when the underlying summary appears accurate.\textsuperscript{\cite{goodman2024accuracy}} Clinical decision-making requires a clear distinction between what was documented in the assessment and what an AI inferred to fill a gap. When summaries blur this distinction, they pose a safety risk regardless of how well they score on automated quality metrics. None of the automated evaluation methods detected this behaviour, and in this study only expert clinical review revealed it. Whether automated methods detect such errors is likely to depend on the evaluator model and on how the evaluation prompt defines unsupported content, as LLM evaluator results can differ depending on the evaluator used.\textsuperscript{\cite{sarvari2025llm}} Automated metrics can also diverge from clinician judgement more broadly. Fraile Navarro et al.\ found that ChatGPT scored lowest on ROUGE but highest when summaries were evaluated by clinicians.\textsuperscript{\cite{fraile2025expert}} Future work should test whether evaluation prompts designed specifically to separate documented content from inferred content can detect such errors at scale.

\subsection{Audience Comparison: Implications for Summary Design}

The finding that care staff summaries consistently scored higher than clinician summaries by 11--13\% across both settings and all data preparation approaches warrants discussion. Clinician summaries were prompted to be comprehensive and technically detailed. Care staff summaries were prompted to be practical and action-oriented in simpler language. The higher quality scores for care staff summaries suggest that focused, accessible content aligned better with multiple modified PDQI-9 dimensions---particularly Succinct (+26.7\% and +22.4\% in HC and LTCF respectively) and Organised and Comprehensible (both +9--10\%).

This does not mean care staff summaries are better for all purposes. Clinician summaries attempt to cover more ground within the same length constraints, and technical language may be entirely appropriate for a clinical audience. Simplifying clinical text involves trade-offs. One study converting discharge summaries into patient-friendly language found large gains in readability but also omissions and inaccuracies; the authors attributed the omissions partly to optimising for readability.\textsuperscript{\cite{zaretsky2024generative}} The quality scores were also assigned by an LLM evaluator applying the same criteria to both audiences, using an instrument originally designed for clinicians assessing clinical notes.\textsuperscript{\cite{stetson2012pdqi9}} Because results from LLM evaluators can differ systematically depending on the evaluator used,\textsuperscript{\cite{sarvari2025llm}} the evaluator may have judged plain language as more comprehensible and succinct and under-credited appropriate technical content in clinician summaries. The audience difference may therefore partly reflect how quality was measured rather than a true difference in usefulness to each intended reader. Future evaluation should assess summaries against the needs of their intended audience, ideally with reviewers drawn from that audience, and examine how clinician summary design can be improved without sacrificing technical completeness.

\subsection{No Detected Ethnic Bias}

Ensuring that AI-generated summaries are of equal quality and accuracy for Māori and non-Māori patients is increasingly important because the number of older Māori (aged 65 and over) is projected to more than double from 48,500 in 2018 to 109,400 in 2034.\textsuperscript{\cite{officeforseniors2019betterlife}} Māori experience disproportionate burden of chronic co-morbidities at earlier ages than non-Māori, reflecting the long-standing effects of colonisation, racism, socioeconomic disadvantage, and barriers to culturally safe health services.\textsuperscript{\cite{waitangi2019hauora}} The consistent finding of no systematic ethnic bias across three independent evaluation methods and two care settings provides preliminary evidence suggesting that current processes used to develop AI-generated interRAI summaries do not add to inequities. Careful system design is important, as bias can depend heavily on model choice. One evaluation of long-term care summaries found gender bias in one contemporary model but not another, expressed through differences in content and emphasis, such as women's needs being downplayed, rather than overall quality alone.\textsuperscript{\cite{rickman2025gender}} Because fairness relates to content, emphasis, and clinical assumptions as well as overall quality, our use of three complementary methods, examining quality scores, semantic content, and qualitative differences in language and emphasis, strengthens confidence in this result.

This finding must be interpreted with caution. The assessment data itself may be biased and summarisation could, in turn, be affected by this. Automated methods can detect quantitative differences in scores or content but cannot assess cultural safety, appropriateness, or subtle stereotyping. The evaluation did not incorporate review by Māori health data experts or community consultation. The absence of detected bias is encouraging, not conclusive.

\subsection{Clinical and Public Health Implications}

Managing the health and care needs of a rapidly ageing population is one of the defining challenges facing health systems worldwide, and these findings carry direct implications for clinical AI system development and deployment in aged care settings.

\begin{enumerate}
\item \textbf{Data enrichment as a prerequisite.} Our findings suggest that data enrichment should be treated as a prerequisite rather than an optional step for LLM-based summarisation of structured assessment data. Organisations deploying AI on structured clinical data should invest in enrichment infrastructure before evaluating model architectures or prompt strategies.

\item \textbf{Setting-specific evaluation of RAG.} An approach that reduces errors in one clinical context may increase them in another. The divergence observed between HC and LTCF settings suggests that one-size-fits-all RAG deployment may be insufficient.

\item \textbf{Expert clinical review.} Automated metrics provided a scalable, systematic evaluation across 560 summaries, but they did not detect a safety concern that an experienced clinician identified. The combination of automated and expert evaluation methods is more informative than either alone.

\item \textbf{A practical pathway for New Zealand.} Enriched data without RAG provides the best balance of quality, safety, and reliability for most cases. For complex cases, RAG may add organisational value, but only with explicit prompt instructions that prevent assumption-making when source data is incomplete. This is consistent with evidence that structured prompting, including instructing the model to mark missing information as ``unknown'', reduced major hallucinations in clinical note generation.\textsuperscript{\cite{asgari2025framework}} Ambient AI documentation systems have recently demonstrated large-scale real-world adoption, with one deployment reaching over 2.3 million encounters and high clinician acceptance,\textsuperscript{\cite{alcazarperal2026realworld}} illustrating that clinical AI summarisation can reach practical acceptance when supported by validation and clinician oversight. Whether interRAI summarisation can follow a similar pathway remains to be established.

\item \textbf{Ongoing stakeholder feedback.} The focus groups conducted with clinicians and care staff provided additional practical guidance on summary format, language, and presentation that informed prompt refinement throughout this study. Future clinical deployment should incorporate ongoing stakeholder feedback as a core quality assurance mechanism.
\end{enumerate}

\subsection{Limitations}
\label{sec:limitations}

This study has several limitations. First, sample sizes were modest (40 patients per setting for main evaluation), limiting statistical power for detecting smaller effects. Second, Pacific peoples were not included in the bias analysis due to sample size constraints---an important gap given significant health inequities experienced by Pacific communities in New Zealand, including higher rates of diabetes and stroke among older adults.\textsuperscript{\cite{abeynesbit2023chronic}} Third, the evaluation used GPT-4.1 as both summary generator and automated evaluator, which may introduce systematic blind spots; while this approach is consistent with established LLM-as-a-Judge methodologies,\textsuperscript{\cite{sarvari2025llm}} findings were partially validated through expert clinical review. Fourth, expert clinical review was limited to five HC cases with a single reviewer, providing qualitative insight rather than statistically generalisable findings. Fifth, all evaluation occurred in a controlled research environment rather than real clinical workflows, and performance in live deployment may differ.

A further limitation concerns whether the quality achieved is sufficient for practical use. Our mean Modified PDQI-9 scores of 3.82--3.92 of 5, together with the observed hallucination and omission counts and limited expert review, indicate clear improvement from enrichment but do not by themselves establish acceptability for clinical use. Acceptability is likely to be specific to both the setting and the audience. A summary may be acceptable for one purpose, such as giving a care worker context about a client, yet not for another, such as informing a clinician's treatment decision, where a minor misstatement could contribute to error. Establishing acceptability thresholds for different settings and audiences, and validating summaries in live workflows, are essential next steps.

\section{Conclusions}

This study shows that LLM-generated summaries of interRAI assessments are feasible and can achieve reasonably good quality, with enriched summaries reaching mean Modified PDQI-9 scores of 3.82 and 3.92 of 5 in Home Care and Long-Term Care Facilities. Codebook-based data enrichment improved summary quality by approximately 9\% and reduced major hallucinations by 35--39\% across both care settings, a pattern supported by expert clinical review. Whether this level of quality is sufficient for clinical use in each setting and for each audience remains to be established.

The Codebook methodology developed here---systematically mapping every assessment field to a clinically meaningful description---can serve as a methodological template for other structured health data applications, within New Zealand and internationally, wherever interRAI or similar structured assessment instruments are used.

RAG-enhanced summaries showed organisational benefits for complex cases but introduced a tendency to fill data gaps with plausible but unverified assumptions---a safety concern not detected by automated evaluation. Setting-specific validation and explicit prompt instructions about handling missing data are recommended before deploying RAG in clinical contexts.

No systematic ethnic bias was detected between Māori and European patients across three complementary evaluation methods. This finding is encouraging, but bias evaluation for Pacific peoples and expert review by Māori and Pacific health researchers are essential next steps before clinical deployment.

Future research priorities include larger-scale evaluation with Pacific peoples included, expert review by Māori and Pacific clinicians, enhanced prompt engineering to prevent assumption-making when source data is incomplete, real-world pilot testing in live clinical workflows, and the development of agentic approaches that move beyond automated assessment toward automated improvement and correction of summaries, reducing hallucinations and omissions while preserving safety.

\section*{Acknowledgements}

The authors thank Te Whatu Ora - Health New Zealand for providing access to the de-identified interRAI dataset, and the National AI \& Algorithms Expert Advisory Group (NAIAEAG) for governance oversight. We thank the clinical expert, Sally Aydon, who provided feedback on generated summaries. We acknowledge Karen Goymour (Te Whatu Ora) for interRAI domain expertise.

\section*{Conflict of Interest}

None declared.

\section*{Data and Code Availability}
The de-identified interRAI assessment data used in this study are not publicly available due to health information privacy requirements governed by Te Whatu Ora - Health New Zealand and oversight by the National AI \& Algorithms Expert Advisory Group (NAIAEAG). The prompt templates, Codebook structure, and evaluation pipeline code are available from the corresponding author upon reasonable request and subject to institutional data governance requirements.

\newpage
\printbibliography[title={References}]

\ifjournal
\newpage
\section*{Figure Captions}

\textbf{Figure 1.} interRAI Summary Generation System Architecture, showing the data flow for the three data preparation approaches. All patient data remained within New Zealand research infrastructure; only de-identified text was transmitted for summary generation.

\textbf{Figure 2.} Major Error Patterns by Setting and Data Preparation Approach. (a) Home Care showed a continuous reduction in major hallucinations across all enriched approaches. (b) LTCF showed a substantial reduction with the enriched-only approach, but the addition of RAG partially reversed this improvement, though major hallucinations remained below the raw baseline. Major omissions remained relatively stable across approaches in both settings. Differences between enriched-only and RAG were not statistically significant in either setting (HC: \textit{P} = 0.634; LTCF: \textit{P} = 0.159). Colour available in the online version.
\fi

\end{document}